\documentclass[letterpaper]{article} 
\usepackage[preprint]{_sty/aaai2027}  
\usepackage[hyphens]{url}  
\usepackage{graphicx} 
\usepackage{natbib}  
\usepackage{caption} 
\usepackage{algorithm}
\usepackage{algorithmic}
\usepackage{comment}
\usepackage{multirow}
\usepackage[table]{xcolor}
\usepackage{colortbl}
 
\usepackage{newfloat}
\usepackage{listings}
\usepackage{amssymb}
\usepackage{amsmath}
\DeclareCaptionStyle{ruled}{labelfont=normalfont,labelsep=colon,strut=off} 
\floatstyle{ruled}
\newfloat{listing}{tb}{lst}{}
\floatname{listing}{Listing}

\usepackage{booktabs}

\title{Exploiting Token–Expert Affinity for Efficient Distributed DLM-MoE Inference}
\author {
    Xinhao Sun\textsuperscript{\rm 1},
    Maoliang Li\textsuperscript{\rm 1},
    Huadong Zhang\textsuperscript{\rm 1},
    Zihao Zheng\textsuperscript{\rm 1},\\
    Jiayu Chen\textsuperscript{\rm 1},
    Xiang Chen\textsuperscript{\rm 1}\corresponding
}
\affiliations {
    \textsuperscript{\rm 1}School of Computer Science, Peking University\\
    \textsuperscript{\rm 2}School of Electronics Engineering and Computer Science, Peking University\\
    jiayu.chen.25@stu.pku.edu.cn, 2400013188@stu.pku.edu.cn, xiang.chen@pku.edu.cn
}

\begin{document}

\maketitle

\begin{abstract}
Diffusion language models (DLMs) have emerged as a promising alternative to auto-regressive models with block-wise parallel decoding.
    However, as DLMs adopt Mixture-of-Experts (MoE) architectures to scale model capacity, the combination of parallel decoding and token-wise routing causes \emph{expert explosion}: 
        tokens processed concurrently activate a large fraction of the expert pool, incurring substantial computation and cross-device communication under distributed deployment.
Existing methods mostly adopt an expert-centric perspective, which regulates only expert activation, 
    thereby overlooking the underlying token-expert coherence including token-wise routing distribution and expert co-activation patterns, which provides important locality exploitation opportunities.
We instead formulate DLM-MoE inference from a joint token-expert perspective, characterizing \textbf{\textit{token-expert affinity}} that captures both token groups with correlated expert activation and experts repeatedly co-activated by overlapping token groups.
    Subsequently, we develop an affinity-aware distributed inference framework that coordinates expert placement, token assignment, and runtime adaptation.
Experiments on typical benchmarks demonstrate that our method achieves up to $1.36\times$ speedup with little accuracy degradation.

\end{abstract}

\section{Introduction}
\label{sec:intr}

\begin{figure*}[!t]
    \centering
    \includegraphics[width=\textwidth]{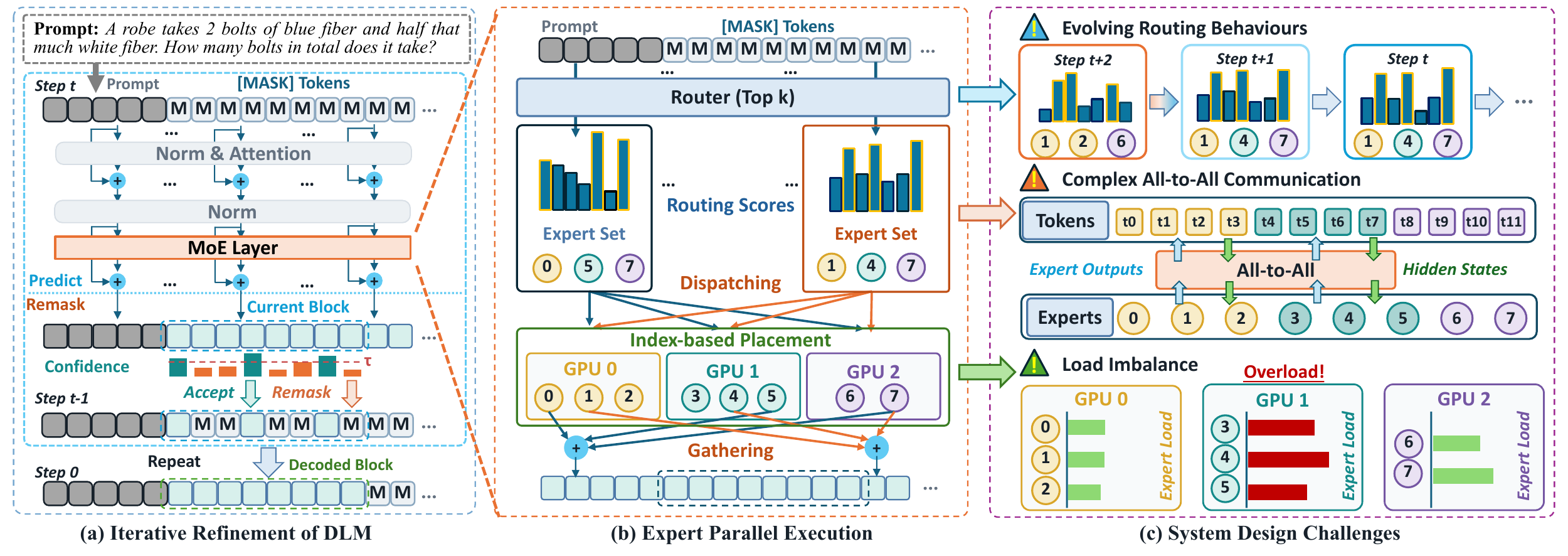}
    \caption{
    Overview of distributed inference of DLM-MoE. (a) Sequence refinement in DLM. (b) Execution flow of each MoE layer in DLM-MoE. (c) Key challenges and observations.
    }
    \label{fig:1}
\end{figure*}

Diffusion large language models (DLMs) address limitations of autoregressive (AR) generation by adopting bidirectional attention~\cite{li2022diffusion,sahoo2024mdlm,han2023ssd,zhang2026ecdlm}, 
which enables parallelized decoding and positions DLMs as a compelling alternative to conventional AR models~\cite{nie2026large, ye2025dream, khanna2025mercury}.     
    To further scale model capacity, recent DLMs increasingly integrate with Mixture-of-Experts (MoE) architectures~\cite{zhu2025llada,bie2025llada2}.

However, combining block-parallel diffusion decoding with token-wise MoE routing introduces a fundamental efficiency challenge, which we refer to as \textit{expert explosion}:
    DLM's parallel decoding generates a large amount of token-to-expert routing requests in each diffusion step. 
    As each token is independently routed to its top-ranked experts, tokens collectively cover a large fraction of the expert pool~\cite{feng2026dmoe}, generating fragmented token batches across experts and enlarged active parameter set.
    This can result in substantial computational inefficiency and intensive token-to-expert communication, thereby leading to high latency.

To tackle \textit{expert explosion}, existing works mostly focus on  \textbf{\textit{expert-perspective}} optimization that \textit{regulates activated experts} ~\cite{liu2024efficient,chen2022task,lu2024not}.
    For DLMs specifically, dMoE~\cite{feng2026dmoe} aggregates token-level router scores into block-level expert scores and restricts token routing within a high-score expert subset, thereby reducing the number of uniquely activated experts.
    TEAM~\cite{wei2026team} identifies hot tokens based on temporal-spatial locality to construct a necessary expert set, and limits cold-token routing within this set to reduce redundant expert activations.
    Such expert-set reduction not only introduces an efficiency-quality dilemma by deviating token decoding results~\cite{chen2026des}, but also discards how routing decisions are origanized across tokens.

In contrast, from the \textbf{\textit{token perspective}}, token-wise routing exhibits group correlation rather than isolated expert selections, since tokens are jointly contextualized within a diffusion block.
    Specifically, we observe \textit{routing clusters} in token-expert joint distribution: tokens with similar expert routing form token routing groups, while experts activated by the same token groups form corresponding expert activation groups.
    Such coupled clusters further induce an inter-group mapping, capturing which groups of tokens are predominantly routed to which groups of experts.
    In addition, as token representations are iteratively refined, this mapping exhibits continuous \textit{runtime evolution}: token-expert routing patterns tend to remain stable across adjacent steps, yet gradually drift over longer intervals.

We refer to this evolving inter-group mapping between token and expert as \textbf{\textit{token--expert affinity}}.
    When distributed execution is unaware of such structure, three system inefficiencies arise.
    \textbf{(1) Dispersed expert activation.}
        Experts in the same activation group may reside on different GPUs in typical systems, forcing corresponding tokens to be dispatched to remote devices, thereby increasing communication fan-out.
    \textbf{(2) Fragmented token routing.}
        Tokens with correlated expert groups may be independently assigned to different expert instances, splitting related routing requests into small expert batches and creating extra inter-device traffic.
    \textbf{(3) Rigid runtime mapping.}
        As denoising progresses, static token-expert allocation strategy gradually becomes misaligned with the current routing cluster, causing locality to deteriorate.
    Therefore, \textbf{\textit{expert perspective}} alone is insufficient to eliminate communication overhead and load imbalance.

To address these issues, we design an affinity-aware distributed DLM-MoE inference framework that extracts token-expert correlation from routing traces and maps them to physical devices.
    (1) First, we practice \textbf{\textit{expert allocation}} by co-locating experts in the same activation group to improve execution locality, while replicating hot experts to mitigate load imbalance.
    (2) Second, we perform \textbf{\textit{token assignment}} to determine each token's output gathering device via routing groups, consolidating dispatch and gathering while respecting device capacity.
    (3) Finally, we conduct \textbf{\textit{runtime adaptation}} to address affinity drift by periodically reconstructing expert allocation from recent routing traces, exploiting the short-term stability between successive steps.

We evaluate our framework with LLaDA-2.0-Mini and LLaDA-MoE under typical distributed settings.
    Compared with representative methods including dMoE and TEAM, our method achieves a $1.36\times$ speedup and reduces load imbalance and communication overhead by up to 23\% and 31\% respectively, without generation quality degradation.

\section{Background and Challenges}

\subsection{Distributed Inference of DLM-MoE}
The inference process of DLM is illustrated in Fig.~\ref{fig:1}(a), which begins by initializing the response with $N$ [MASK] tokens, where the response is partitioned into $N/B$ blocks, each block containing $B$ tokens~\cite{wu2026fastdllm,wu2026fastdllmv2}. 
    Within each block, DLM iteratively samples from the [MASK] tokens and produces token predictions with confidence scores.
    Only tokens whose confidence exceeds a predefined threshold $\tau$ are accepted, while the others are re-masked for subsequent iterations.
    Once all positions within a block are unmasked, the block is cached and decoding proceeds to the next block~\cite{ma2025dkvcache,liu2026dllmcache,jiang2026d2cache}.

DLM-MoE introduces a large number of experts that require substantial resources, making single-GPU execution infeasible.
    Following typical AR MoE deployment, we apply tensor parallelism to attention layers and expert parallelism to MoE layers, with experts uniformly partitioned by index~\cite{he2021fastmoe,rajbhandari2022deepspeedmoe}.
    As shown in Fig.~\ref{fig:1}(b), tensor-parallel attention leaves each GPU with a copy of the hidden states of all tokens in the current block.
    For the subsequent MoE stage, one GPU is designated as the home GPU of each token.
    Requests to experts hosted on other GPUs are dispatched to the corresponding devices, where tokens are grouped by expert for execution.
    After expert execution, remote outputs are returned to the token's home GPU, which aggregates all selected expert outputs and materializes the updated MoE hidden state.
    Both dispatch and output gathering involve all-to-all communication, while skewed expert activation can further cause device workload imbalance.

\subsection{Expert/Token Singular Perspective}
Existing methods primarily summarize DLM-MoE routing through expert-side statistics, such as activation frequency and the number of uniquely activated experts~\cite{feng2026dmoe,wei2026team}.
    These statistics reveal workload skewness and support hot-expert identification, but discard the identities of the tokens that induce expert activation.
To expose the information lost by this abstraction, we additionally inspect the same routing trace from the token perspective.
    Each token selects a specific expert combination, which determines how its execution is distributed across physical devices.
    However, inspecting individual token routes alone does not reveal activation correlation among experts.
    Therefore, neither expert frequency nor isolated token routes are sufficient for a efficient distributed execution.

\subsection{System Challenges}
Though expert distribution reveals workload skewness, under expert parallelism, routing decisions are materialized as cross-GPU transfers and device-level workloads, making execution efficiency depend on how token-expert allocation align with the physical expert layout.
\textbf{Challenge-1: Locality-Aware Expert Placement.}
    When a token's selected experts are scattered across GPUs, its execution spans more devices and produces smaller per-device batches.
    However, activation frequency cannot indicate how they should be grouped to improve locality, while aggressive co-location may aggravate workload imbalance.
    \textbf{Challenge-2: Communication-Efficient Token Assignment.}
    Token assignment determines where expert outputs are aggregated and where the updated MoE hidden state is materialized.
    Assigning a token to a GPU that hosts few of its selected experts increases remote output gathering.
    Yet expert-side statistics discard token-specific expert combinations, making locality-aware and balanced assignment difficult.
    \textbf{Challenge-3: Runtime-Aware Execution Mapping.}
    As token states evolve, a fixed execution plan gradually becomes misaligned with current routing pattern, whereas frequent reconfiguration introduces additional parameter-movement overhead, thereby necessitating the exploitation of routing structures reusable across nearby steps.
Resolving these challenges requires modeling token routing and expert activation jointly.

\section{Token--Expert Affinity}
\label{sec:analysis}

Existing analyses focus on expert-perspective statistics, which reveal workload distribution but obscure the token-expert correlation that determines execution locality.
    In this section, we investigate the joint token-expert distribution, then formally formulate token-expert affinity and finally reveal the evolution of this structure throughout denoising.

\subsection{Token--Expert Joint Distribution}
\begin{figure}[tb]
    \centering
    \includegraphics[width=0.9\linewidth]{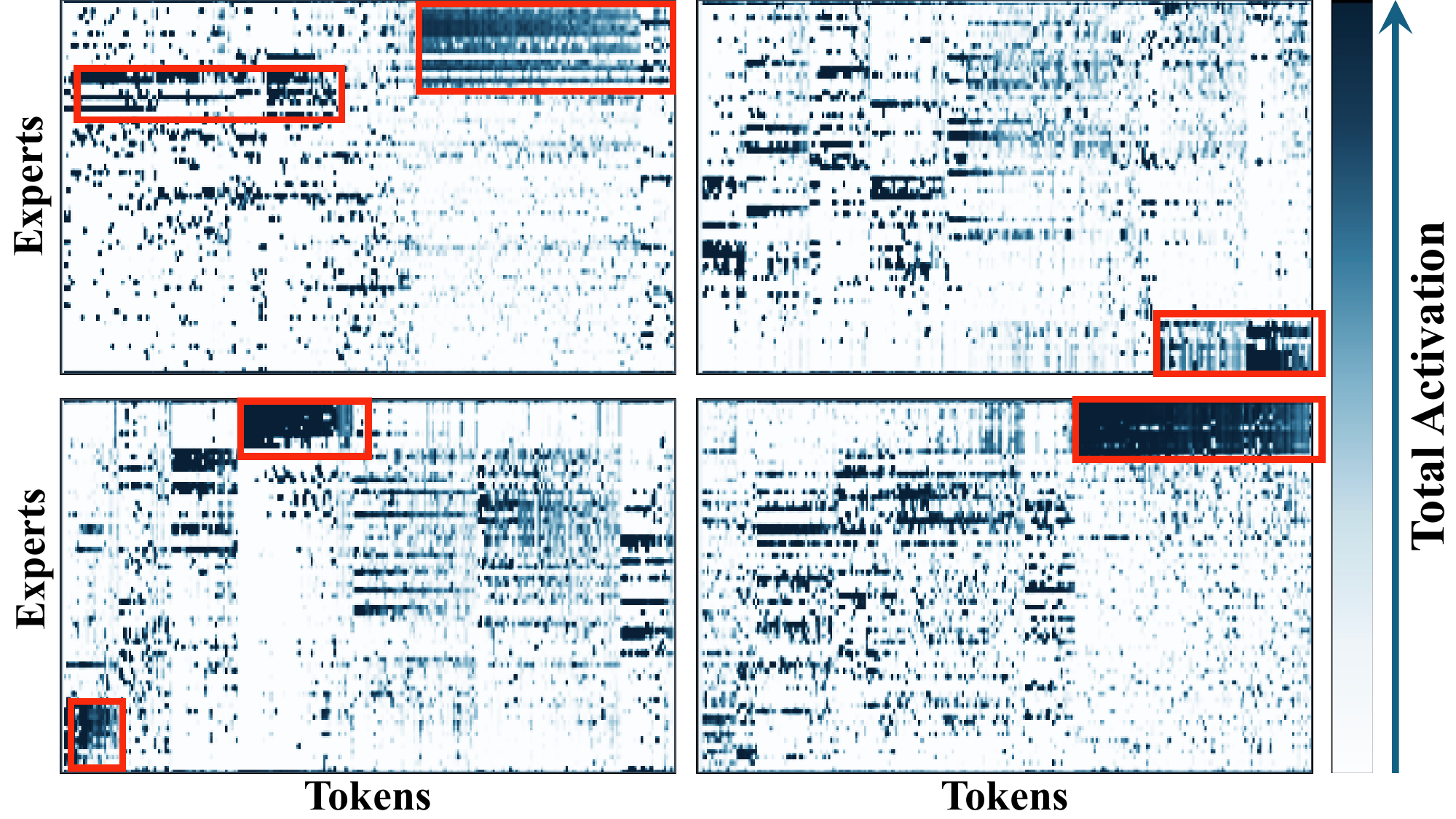}
    \caption{Joint Distribution of Token-Expert Routing}
    \label{fig:analysis_1}
\end{figure}

To expose the correlation between token and expert, we investigate into the routing trace of MoE, with the routing matrix denoted $\mathbf{R} \in \mathbb{R}^{N \times E},$ where $R_{i,e}$ records the accumulated count of token $i$ activating expert $e$.
    We apply spectral clustering to $R$ for potential correlation extraction.

Fig.~\ref{fig:analysis_1} visualizes $\mathbf{R}$ sampled from different layers. 
    Note that we reorder token and expert indices by cluster for display purpose (without affecting routing decisions). 
    The reordered activation heatmap reveals a \textit{block pattern}: token-expert activation forms dense, deeply-colored blocks, indicating significant correlation between some set of experts and tokens.
    Such joint pattern can further induce two complementary token-token and expert-expert patterns:
\textbf{(a) Expert Activation Group:} 
    Adjacent expert rows exhibit similar activation patterns across token positions.
    Experts within the same visual block are repeatedly activated by similar token positions, thereby forming an expert activation group.
    Such groups indicate which experts are likely to be jointly requested and therefore benefit from physical co-location.
\textbf{(b) Token Routing Group:}
    Adjacent token columns exhibit similar routing patterns across experts.
    Tokens within the same visual block repeatedly select similar expert sets and thus form a token routing group.
    Their complete routing profiles determine whether the corresponding expert outputs can be produced and aggregated locally under a given distributed layout.
The heatmaps also expose workload skewness. 
    Hot experts appear as horizontally dense rows with consistently high activation counts.

\paragraph{Observation 1: Joint distribution reveals cluster correlation between tokens and experts.}
    By retaining token identities, we expose both token routing groups and the expert activation groups induced by them.
    Further, these two groupings induce correlation between token groups and expert groups, which we term \textbf{token--expert affinity}:
        experts within the same activation group largely serve a certain correlated group of tokens, while tokens in the same routing group largely activates the same set of experts. 
    Compared with singular expert frequencies, this joint grouping pattern exposes sufficient locality guidance for expert co-location and token assignment.

\begin{figure}[tb]
    \centering
    \includegraphics[width=0.9\linewidth]{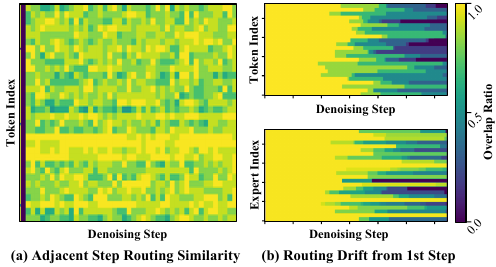}
    \caption{Runtime Evolution of Token-Expert Affinity}
    \label{fig:analysis_2}
\end{figure}

\subsection{Token-Expert Affinity Formulation}
We formulate \textbf{\textit{token--expert affinity}} as the correlation between token routing and expert activation extracted from the joint distribution.
    From the expert side, we have
\begin{equation}
\begin{aligned}
    \mathbf{A}^{E} &= \mathbf{R}^{\top}\mathbf{R},\\ 
    A^{E}_{e,e'}   &= \sum\nolimits_{i=1}^{E} R_{i,e}R_{i,e'}.
\end{aligned}
\end{equation}
Each off-diagonal entry \(A^{E}_{e,e'}\) measures the weighted activation correlation between experts \(e\) and \(e'\), exposing expert activation groups that can guide locality-aware placement.
    Expert workload is represented separately by \(f_e\), which provides the basis for load balancing and hot-expert identification.
From the token side, we have
\begin{equation}
\begin{aligned}
    \mathbf{A}^{T} &= \mathbf{R}\mathbf{R}^{\top},\\
    A^{T}_{i,j} &= \sum\nolimits_{e=1}^{E} R_{i,e}R_{j,e}.
\end{aligned}
\end{equation}
    Each entry \(A^{T}_{i,j}\) measures the weighted similarity between the routing profiles of token positions \(i\) and \(j\).
    For a binary single-step routing trace, \(\mathbf{A}^{E}\) and \(\mathbf{A}^{T}\) reduce to the corresponding overlap counts between expert activation sets and token routing sets, respectively.
The token-side formulation further reveals that execution locality depends on each token's complete routing profile rather than expert frequency alone.
    Given an expert-device mapping, the selected expert combination determines the devices involved in producing and aggregating each token's outputs, motivating token-level assignment based on the physical expert layout.
    Together, \(\mathbf{A}^{E}\), \(\mathbf{A}^{T}\), and the routing trace characterize expert activation groups, token routing groups, and their correspondence.


\subsection{Runtime Evolution of Token--Expert Affinity}

The preceding analysis characterizes \textbf{token--expert affinity} within a single step.
    However, their routing decisions evolve as tokens are progressively decoded, leading to changes in cluster formation and mapping between token and expert groups.
    In the \textbf{\textit{short term}}, Fig.~\ref{fig:analysis_2}(a) compares the expert sets selected by each token at consecutive denoising steps.
    Most tokens retain a substantial portion of their routing destinations between adjacent steps.
    Consequently, the token co-destination and expert co-activation structures do not reorganize completely after each iteration.
    In the \textbf{\textit{long term}}, as shown in Fig.~\ref{fig:analysis_2}(b), expert selections at distant steps differ considerably, because progressively decoded tokens alter both token representations and the resulting expert demand.
    An expert allocation constructed from early-step statistics can therefore become increasingly misaligned with the current routing structure.

\paragraph{Observation 2: Token-Expert affinity exhibits both short-term stability and long-term drifting.}
    Token--expert affinity remains largely consistent between adjacent denoising steps, but gradually drifts over longer intervals.
    This property allows the routing result of the current step to guide token assignment in the next step, while requiring expert allocation to be update periodically.
\section{Affinity-Aware Distributed DLM-MoE}

\begin{figure*}[t]
    \centering
    \includegraphics[width=\textwidth]{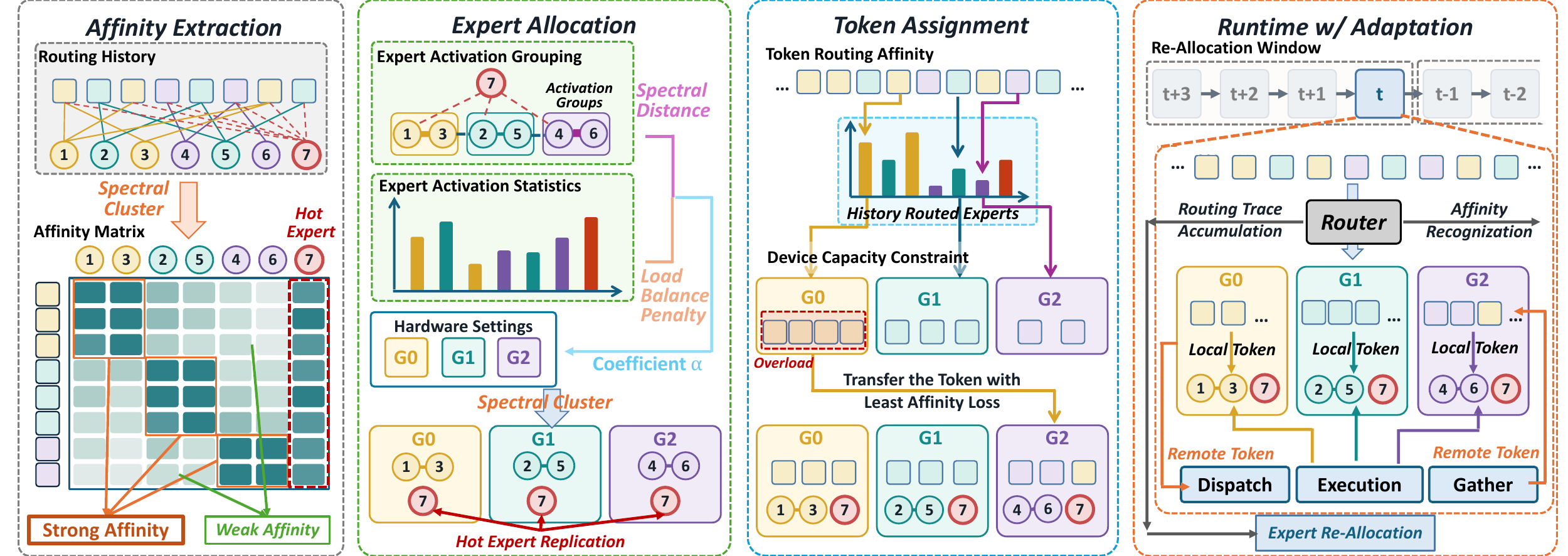}
    \caption{
    Overview of the proposed framework.
    Routing traces guide expert allocation and token assignment.
    Local token-expert pairs bypass payload communication, while runtime
    adaptation updates the execution plan as routing patterns evolve.
    }
    \label{fig:method}
\end{figure*}

\textbf{\textit{Token-Expert Affinity}} exposes expert activation groups, token-specific routing profiles, and their runtime evolution.
    We translate these properties into physical expert- and token-device mappings through the framework illustrated in Fig.~\ref{fig:method}.
    (1) \emph{Expert Allocation} maps each logical expert to devices, by placing experts with strong co-activation affinity on the same device and replicates hot experts to multiple devices for load balance.
    (2) \emph{Token Assignment} maps each token to a home GPU which maintains the token state and gathers its expert outputs. By assigning tokens close to their selected experts, therefore reduces cross-GPU gathering.
    (3) \emph{Runtime Adaptation} scheduler updates token assignment at each denoising step and periodically recomputes expert allocation from recent routing traces.

\subsection{Expert Allocation with Activation Group}
In distributed inference with $G$ devices, we need to construct an expert-device mapping $\mathcal{D}(e) \subseteq \{1,\ldots,G\}$ for each MoE layer, where \(\mathcal{D}(e)\) denotes the GPUs hosting physical instances of logical expert \(e\).
    Based on co-activation analysis in Sec.3.2, a large \(A^{E}_{e,e'}\) indicates that experts \(e\) and \(e'\) are frequently activated by the same token.
    Placing such experts on the same GPU increases the frequency that experts selected by a token are jointly available on the same device, thus mitigating cross-device communication compared with general systems that partition experts by random or index.

To implement this, we apply \textbf{\textit{expert spectral clustering}} to partition experts into $G$ groups and then mapped to each device.
    Specifically, we treat experts as nodes in a weighted graph with adjacency matrix \(\mathbf{A}^{E}\).
    Spectral decomposition of its normalized Laplacian maps each expert \(e\) to a low-dimensional representation \(\mathbf{x}_e\), in which experts with similar token activations remain close.
Clustering solely by spectral distance may concentrate several frequently activated experts on the same device.
    We therefore incorporate expert frequency into the clustering objective:
\begin{equation}
    \min_{\{c_e\}} (1-\alpha)
    \sum_{e=1}^{E} \left\| \mathbf{x}_e-\boldsymbol{\mu}_{c_e} \right\|_2^2
    +
    \alpha \sum_{g=1}^{G}
    ( \sum_{c_e=g} f_e -\bar{f} )^2,
\end{equation}
    where \(c_e\) denotes the assigned GPU group, \(\boldsymbol{\mu}_{c_e}\) is its centroid, and \(\bar{f}\) is the average expert load per GPU.
    The first term preserves activation-group locality, whereas the second penalizes workload concentration.

Though expert grouping improves computation locality, highly activated experts can still generate substantial remote communication and unbalanced workload with only one device allocated.
    We address this issue by \textbf{\textit{hot expert replication}}. 
    We compute the fraction of token-to-expert assignments received by expert \(e\) and an expert is classified as hot when the fraction exceeds a threshold \(\kappa\):
\begin{equation}   
    \mathcal{H} = \left\{e \mid p_e > \kappa\right\}, \text{where}\ p_e = {f_e} / {\sum\nolimits_{e'=1}^{E} f_{e'}}.
\end{equation}
    For each \(e\in\mathcal{H}\), each GPU holds a replica of expert $e$.
    Consequently, token selecting a hot expert can always be served on the its home GPU, thus eliminating remote dispatch and output gathering for these tokens and distributes their execution across all devices.

\subsection{Routing-Aware Token Assignment}
After tensor-parallel attention, all GPUs hold the pre-MoE hidden states of the current block.
    We assign each token to a home GPU for the MoE stage, which aggregates the token's selected expert outputs and materializes its updated hidden state.
    The token-side analysis shows that this assignment should depend on the complete expert combination selected by each token rather than on expert frequency alone.

Let \(\widehat{\mathcal{S}}^{(l)}_i\) denote the predicted expert set of token \(i\).
    Given the expert-device mapping \(\mathcal{D}(e)\), we measure the affinity between token \(i\) and GPU \(g\) as
\begin{equation}
    V_{i,g} =
    \sum\nolimits_{e\in\widehat{\mathcal{S}}_i}
    \mathbb{I}\left[ g\in\mathcal{D}(e) \right],
\end{equation}
    where \(V_{i,g}\) counts the predicted expert outputs of token \(i\) that can be produced locally on GPU \(g\).
Directly assigning each token to GPU with highest affinity may concentrate token states and output aggregation workload on a small number of devices.
    We therefore formulate token assignment as constrained locality maximization:
\begin{equation}
    \max_{\{a_i\}} \sum\nolimits_{i=1}^{N} V_{i,a_i},
    \ \ \mathrm{s.t.}
    \left| \left\{ i\mid a_i=g \right\} \right| \leq C_g,
\end{equation}
    where \(a_i\) denotes token $i$'s home GPU, and \(C_g\) is the token capacity of GPU \(g\), which can be set to \(N/G\) for homogeneous devices.
We solve this problem with a lightweight greedy procedure.
    Each token is first assigned to GPU with highest score.
    For an overloaded GPU, we compute the affinity loss of moving each token to its best underloaded alternative.
    Tokens with the smallest affinity loss are reassigned first until all devices satisfy their capacity constraints.
    This preserves most local expert outputs while balancing token-state maintenance and output aggregation across GPUs.

In practice, we extend the standard EP dispatch--gather pipeline as follows.
(1) \textit{Local Communication Elimination}:
    With expert selections generated by router, each token--expert pair can be classified as local or remote.
    Local ones are written directly into the corresponding expert buffers on home GPU without remote communication.
(2) \textit{Expert-Wise Reordering}:
    Each GPU merges locally generated requests with remotely received requests and reorders them by expert before execution.
    After execution, outputs of remote requests are returned to their corresponding home GPUs, while local outputs remain in place.
Our implementation allows each expert to process its requests as a compact batch, avoiding fragmented execution while improving memory efficiency.

\subsection{Runtime Adaptation}
Runtime adaptation exploits runtime evolution pattern of token-expert affinity by updating token assignment at every step and reconstructing expert allocation only at periodic window boundaries.
    Before enabling affinity-aware execution, the system performs a short warm-up phase using the default index-based expert-parallel mapping.

\paragraph{Per-Step Token Assignment.}
Constructing token assignment from the current routing result would place assignment computation on the critical execution path because expert selections become available only after the router is evaluated.
    We instead use the routing result of step \(t\) to predict the expert sets at step \(t+1\): $\widehat{\mathcal{S}}_i^{\,t+1}=\mathcal{S}_i^{\,t}.$
    After routing at step \(t\), the system asynchronously constructs the next-step assignment vector \(\mathbf{a}_{t+1}\).
    The resulting assignment is cached and applied at the beginning of step \(t+1\).
Though this design introduces a one-step lag, the router is still evaluated at current step, and its actual expert selections determine execution.
    Thus, an inaccurate estimate only reduces physical locality but does not change the model's routing semantics.

\paragraph{Periodic Expert Reallocation.}
Per-step assignment adapts token placement to short-term routing changes, whereas the expert allocation may become stale as the joint routing distribution drifts.
    We divide the denoising process into windows of \(W\) steps.
    Within each window, the system accumulates token-wise routing counts into \(\mathbf{R}\) and records expert activation frequencies \(f_e\).
    At the end of the window, it computes $\mathbf{A}^{E}=\mathbf{R}^{\top}\mathbf{R}$ and invokes the expert allocation procedure.
\section{Experiments}
\label{sec:exp}
\subsection{Experimental settings}
\begin{table*}[t]
\centering

\renewcommand{\arraystretch}{1.08}
\setlength{\tabcolsep}{3.5pt}

\begin{tabular*}{\textwidth}{
    @{\extracolsep{\fill}}
    ll
    *{8}{c}
    @{}
}
\toprule
\multirow{2}{*}{Dataset}
& \multirow{2}{*}{Method}
& \multicolumn{4}{c}{\textbf{LLaDA-MoE}}
& \multicolumn{4}{c}{\textbf{LLaDA2.0-mini}} \\
\cmidrule(lr){3-6}
\cmidrule(lr){7-10}
&
& Quality(\%)
& E2E(s)
& MoE(ms)
& Speedup($\times$)
& Quality(\%)
& E2E(s)
& MoE(ms)
& Speedup($\times$) \\
\midrule

\multirow{4}{*}{HumanEval}
& Vanilla EP
& \textbf{61.6} & 4.72 & 9.730 & 1.00
& \textbf{86.6} & 7.46 & 16.836 & 1.00 \\
& dMoE
& 51.2 & 4.72 & 9.704 & 1.00
& 76.8 & 7.32 & 16.669 & 1.01 \\
& TEAM
& 52.2 & \textbf{3.89} & 9.046 & 1.08
& 83.1 & \textbf{6.62} & 15.032 & 1.12 \\
\rowcolor{gray!20}
\cellcolor{white}
& Ours
& \textbf{61.6} & 4.14 & \textbf{8.022} & \textbf{1.21}
& \textbf{86.6} & 6.72 & \textbf{13.469} & \textbf{1.25} \\
\midrule

\multirow{4}{*}{MBPP}
& Vanilla EP
& \textbf{71.2} & 2.13 & 9.656 & 1.00
& \textbf{81.6} & 5.86 & 16.509 & 1.00 \\
& dMoE
& 70.0 & 2.14 & 9.766 & 0.99
& 63.7 & 5.09 & 16.076 & 1.03 \\
& TEAM
& 52.6 & \textbf{1.96} & 9.596 & 1.01
& 79.2 & 5.41 & 14.615 & 1.13 \\
\rowcolor{gray!20}
\cellcolor{white}
& Ours
& 70.0 & 2.02 & \textbf{8.436} & \textbf{1.14}
& 81.4 & \textbf{4.96} & \textbf{13.068} & \textbf{1.26} \\
\midrule

\multirow{4}{*}{GSM8K}
& Vanilla EP
& \textbf{82.4} & 5.91 & 9.526 & 1.00
& \textbf{91.2} & 32.55 & 16.948 & 1.00 \\
& dMoE
& 81.3 & 5.81 & 9.530 & 1.00
& 86.0 & \textbf{23.79} & 16.888 & 1.00 \\
& TEAM
& 78.9 & \textbf{5.02} & 8.428 & 1.13
& 75.0 & 24.79 & 14.916 & 1.14 \\
\rowcolor{gray!20}
\cellcolor{white}
& Ours
& 81.9 & 5.03 & \textbf{7.824} & \textbf{1.22}
& \textbf{91.2} & 27.69 & \textbf{13.668} & \textbf{1.24} \\
\midrule

\multirow{4}{*}{MATH-500}
& Vanilla EP
& \textbf{58.7} & 9.62 & 9.572 & 1.00
& 72.0 & 70.81 & 17.020 & 1.00 \\
& dMoE
& 52.1 & 9.42 & 9.404 & 1.02
& 67.0 & \textbf{57.63} & 16.686 & 1.02 \\
& TEAM
& 53.1 & 8.43 & 8.394 & 1.14
& 69.7 & 57.71 & 15.436 & 1.10 \\
\rowcolor{gray!20}
\cellcolor{white}
& Ours
& 58.6 & \textbf{8.07} & \textbf{7.030} & \textbf{1.36}
& \textbf{72.4} & 58.02 & \textbf{13.420} & \textbf{1.27} \\
\bottomrule
\end{tabular*}
\caption{
Quality and inference performance across models and datasets.
\textbf{Qual.} denotes Pass@1 for HumanEval and MBPP, and accuracy
for GSM8K and MATH-500. \textbf{E2E} and \textbf{MoE} denote
end-to-end latency and average MoE-forward latency, respectively.
\textbf{Spd.} is the MoE speedup normalized to Vanilla EP under
the same model and dataset.
}
\label{tab:main_results}
\end{table*}
\textbf{Hardware and Evaluation Setup.}
All experiments are conducted on NVIDIA L40 and H200 GPUs. We evaluate distributed inference under multiple expert-parallel configurations and vary the batch size and denoising block length to cover workloads with different degrees of parallelism. 
We report per-query end-to-end latency, measured as the wall-clock time from submitting an individual question to receiving its final output. MoE latency is measured separately using CUDA events. After one warm-up iteration, each performance experiment is repeated three times, and we report the mean latency. Other hardware and workload configurations used for each experiment are specified alongside the corresponding results.

\noindent\textbf{Models and datasets.}
We evaluate two representative models: LLaDA-MoE and LLaDA2.0-mini~\cite{zhu2025llada,bie2025llada2}
on four benchmarks.
GSM8K~\cite{cobbe2021training} and MATH-500~\cite{lightman2024let} evaluate mathematical reasoning, while HumanEval~\cite{chen2021evaluating}
and MBPP~\cite{austin2021program} evaluate code generation.

\noindent\textbf{Baselines and Metrics.}
The original LLaDA-MoE and LLaDA2.0-mini implementations serve as the \textit{Vanilla EP} baselines, both using index-based expert placement. 
    We further compare our method with two representative DLM-MoE acceleration methods, \textit{dMoE} and \textit{TEAM}.
    Note that \textit{TEAM} is originally evaluated on a single GPU, and we extend it to distributed setting by combining its routing strategy with the \textit{Vanilla EP} expert-mapping scheme.

We report the following three metrics.  
    (1) \textit{Generation Quality}: We report accuracy for GSM8K and MATH-500, and Pass@1 for HumanEval and MBPP.
    (2) \textit{End-to-End (E2E) Latency}: We measure the wall-clock time required to generate full response, excluding model loading and dataset preprocessing. 
    (3) \textit{MoE Latency}: We measure the average critical-path latency of one MoE-layer invocation across all layers and denoising steps, including token-expert pair preparation, dispatch, expert computation, and output gathering. 

We apply a block size of 32 and a sequence length of 256 for tested cases. All reported E2E and MoE latency includes the overhead of token assignment and pair classification.

\subsection{Main Results}


\begin{figure}[tb]
    \centering
    \includegraphics[width=\linewidth]{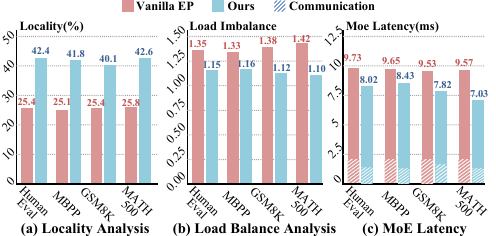}
    \caption{
    Execution-level comparison between Vanilla EP and our method on LLaDA-MoE across four benchmarks.
(a) Token-expert locality, (b) device-level load imbalance, and (c) average MoE latency, where the hatched regions indicate dispatch-and-gather communication latency.
    }
    \label{fig:breakdown}
\end{figure}

Table~\ref{tab:main_results} summarizes model quality and inference performance across two models and four benchmarks, measured on 4 NVIDIA L40 GPUs with batch size = 1 and denoising block size = 32.
    Overall, our method consistently reduces the average MoE-layer latency relative to Vanilla EP, and the improvement generally translates into lower end-to-end latency. 
    Because our method preserves the original logical routing decisions and only re-organizes their physical execution, our method presents negligible quality fluctuation.

Fig.~\ref{fig:breakdown} further explains the source of this improvement. 
    As shown in Fig.~\ref{fig:breakdown}(a), coordinating expert allocation with token assignment substantially increases execution locality, allowing more token-expert pairs to be processed on their source devices. 
    Fig.~\ref{fig:breakdown}(b) shows that the load-aware allocation avoids concentrating token requests on a few devices. 
    Meanwhile, Fig.~\ref{fig:breakdown}(c) shows the resulting reduction in MoE latency, where the hatched regions represent communication time. 
    The smaller communication regions indicate that higher locality effectively removes remote token dispatching and gathering from the critical path. 
    Together, improved locality and balanced expert workloads reduce both communication and computation bottlenecks.

The baselines exhibit different efficiency-quality trade-offs.
dMoE provides little MoE acceleration in most settings, while TEAM achieves moderate speedups at the cost of noticeable quality degradation.
  In contrast, our method achieves 1.14-1.36$\times$ MoE speedup on LLaDA-MoE and 1.24-1.27$\times$ on LLaDA2.0-mini, while maintaining quality close to Vanilla EP.
This shows that optimizing the physical execution of the original routing decisions provides more stable acceleration than restricting expert activation.

\subsection{Component Ablations}

\begin{table}[tb]
\centering

\renewcommand{\arraystretch}{1.06}
\setlength{\tabcolsep}{2.5pt}

\begin{tabular*}{\columnwidth}{
    @{\extracolsep{\fill}}
    lcccc
    @{}
}
\toprule
Config.
& \shortstack{MoE(ms\(\downarrow\))}
& \shortstack{Comm.(ms\(\downarrow\))}
& \shortstack{CR (\%\(\downarrow\))}
& \shortstack{Local.(\%\(\uparrow\))} \\
\midrule

Vanilla
& 8.693 & 1.318 & 15.16 & 25.4 \\

w/o EA
& 6.690 & 1.172 & 17.52 & 30.8 \\

w/o TA
& 6.678 & 1.337 & 20.02 & 25.8 \\

w/o RO
& 6.385 & 1.328 & 20.80 & 39.2 \\

\textbf{Full}
& \textbf{6.373}
& \textbf{0.951}
& \textbf{14.92}
& \textbf{40.1} \\

\bottomrule
\end{tabular*}
\caption{Breakdown analysis of the major components in our method on LLaDA-MoE with GSM8K.}
\label{tab:component_ablation}
\end{table}

We evaluate the contribution of three major components, including expert
allocation (\textbf{\textit{EA}}), token assignment (\textbf{\textit{TA}}),
and runtime optimization (\textbf{\textit{RO}}), on LLaDA-MoE with GSM8K first 100 cases.
Table~\ref{tab:component_ablation} compares Vanilla EP, the full system, and
three leave-one-out variants. We report MoE latency, dispatch-and-gather
communication latency, its ratio to MoE latency (CR), and token-expert
locality.

Removing \textbf{\textit{EA}} decreases locality from 40.1\% to 30.8\% and increases both communication and MoE latency, showing that affinity-guided expert placement provides a more communication-efficient physical layout.
Removing \textbf{\textit{TA}} causes the largest locality loss and substantially raises the communication ratio to 20.02\%, because token ownership is no longer aligned with the placed experts.
Removing \textbf{\textit{RO}} slightly reduces locality and increases communication latency as the execution plan becomes stale. RO maintains its effectiveness through asynchronous assignment and periodic placement refresh.

\subsection{Scalability Analysis}
\begin{figure}[tb]
    \centering
    \includegraphics[width=1\linewidth]{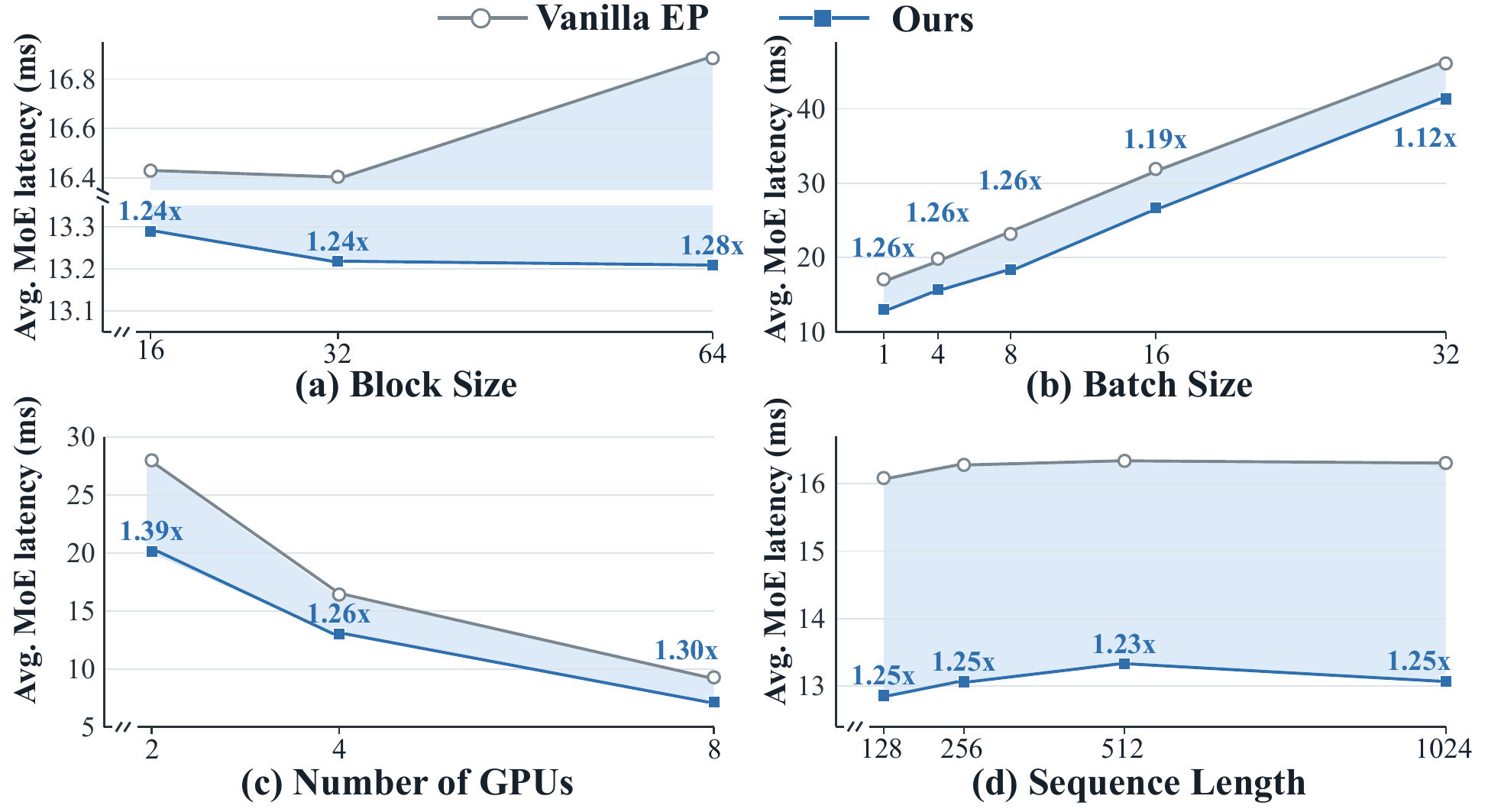}
    \caption{
    Average MoE latency under varying (a) block sizes, (b) batch sizes,
    (c) GPU counts, and (d) sequence lengths.
    }
    \label{fig:scalability}
\end{figure}
\begin{figure}[tb]
    \centering
    \includegraphics[width=1\linewidth]{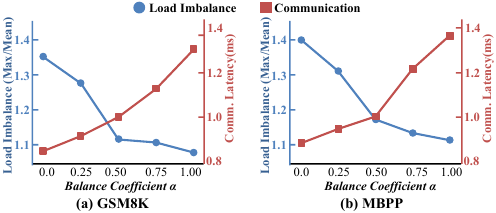}
    \caption{Communication-load balance trade-off on LLaDA-MoE for (a) GSM8K and (b) MBPP. Both experiments use four L40 GPUs, batch size 1, and block size 32. The dashed lines mark the selected coefficient $\alpha=0.5$.}
    \label{fig:tradeoff}
\end{figure}

Figure~\ref{fig:scalability} shows consistent acceleration under all evaluated configurations.
The speedup remains stable across block sizes and sequence lengths, indicating that the benefit is insensitive to these workload dimensions.
For batch sizes up to 8, the method maintains approximately 1.26$\times$ speedup; the gain decreases at larger batches as expert computation occupies a larger fraction of MoE latency.
The method also remains effective from 2 to 8 GPUs, achieving 1.26-1.39$\times$ speedup and demonstrating its applicability to different
expert-parallel scales.

\subsection{Communication-Load Balance Trade-off}

We vary the balance coefficient $\alpha$ from 0 to 1 while keeping all other settings fixed.
A smaller $\alpha$ favors communication locality, whereas a larger value distributes expert workloads more evenly.
As shown in Figure~\ref{fig:tradeoff}, both datasets exhibit the same trade-off.
On GSM8K, the load imbalance decreases from 1.38 to 1.08, while communication latency increases from 0.86\,ms to 1.40\,ms.
On MBPP, the corresponding values change from 1.43 to 1.05 and from 0.89\,ms to 1.35\,ms, respectively.
We select $\alpha=0.5$ as the default because it provides a consistent balance between communication locality and workload balance across both datasets.

\section{Conclusion}
\label{sec:conc}
This paper presents an affinity-aware framework for efficient distributed DLM-MoE inference. 
By modeling the joint relationship between tokens and experts, our framework coordinates expert allocation, token dispatching, and runtime adaptation instead of reducing the original expert activations. 
It clusters and replicates experts according to token-induced demand, assigns token-expert pairs with locality and load balance in mind, and periodically refreshes the execution plan as routing patterns evolve. 
Experiments on multiple models and benchmarks demonstrate that our approach reduces communication and MoE-layer latency while preserving the original routing semantics and generation quality.

\clearpage
\bibliography{_ref/aaai2027}

\end{document}